\documentclass[11pt]{article}

\usepackage[margin=1in]{geometry}
\usepackage[T1]{fontenc}
\usepackage{lmodern}
\usepackage{amsmath,amssymb}
\usepackage{booktabs}
\usepackage{multirow}
\usepackage{graphicx}
\usepackage{caption}
\usepackage{xcolor}
\usepackage[numbers,sort&compress]{natbib}
\usepackage{hyperref}
\hypersetup{colorlinks=true,linkcolor=blue!60!black,citecolor=blue!60!black,urlcolor=blue!60!black}

\newcommand{\crane}{CRANE}
\title{\vspace{-4.5em}\crane: Training-Free Robot Manipulation\\ with a VLM Agent, One Wrist Camera,\\ and One Demonstration per Object}
\author{Sunny Raj\\
Computer Science and Engineering\\
Oakland University\\
\texttt{raj@oakland.edu}
\and
Sumit Kumar Jha\\
Department of Computer \&\\
Information Science \& Engineering\\
University of Florida\\
\texttt{sumit.jha@ufl.edu}}
\date{}

\begin{document}
\maketitle

\begin{figure}[h!]
\centering
\includegraphics[width=\linewidth]{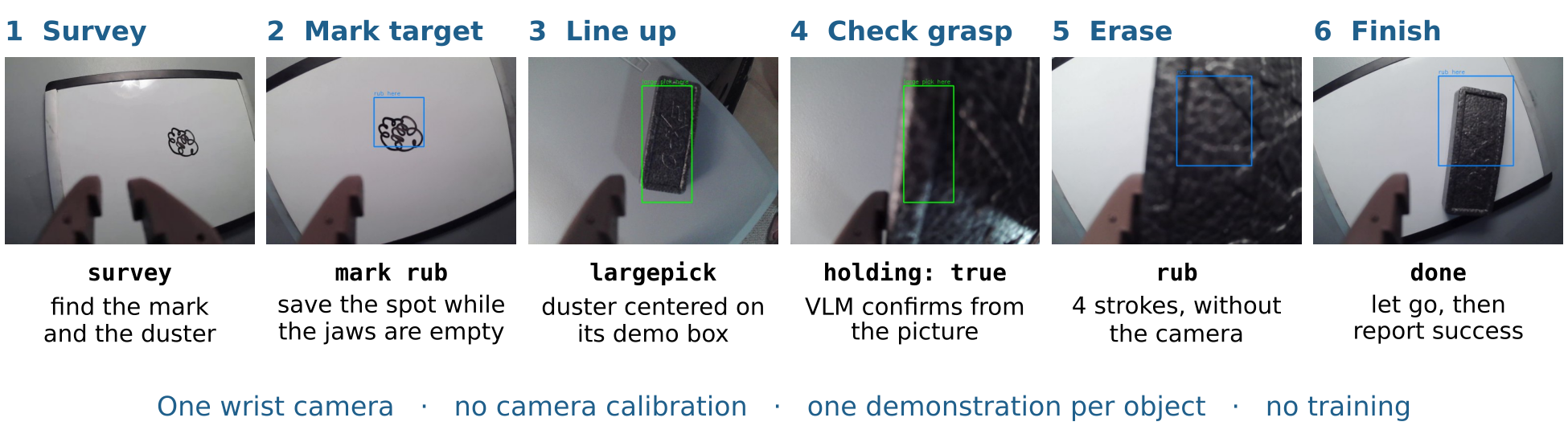}
\caption{\crane{} erasing a whiteboard mark with a duster using an SO-101 robotic arm,
in one run. Each picture is what the wrist camera saw, with the actions the
VLM chose below it. The colored boxes come
from the demonstrations and show where the object should appear before the recorded action is replayed.}
\label{fig:teaser}
\end{figure}

\begin{abstract}
Vision-language-action (VLA) models can perform many manipulation tasks
from text prompts, but they need large demonstration datasets and
fine-tuning for each robot and setting. They are often brittle when the
robot, camera placement or scene changes. We present \crane, a
training-free alternative, in which an off-the-shelf vision-language model
(VLM) controls a low-cost robot arm through an agent harness. The harness
hides joint-level control behind a small set of high-level functions. The
VLM plans the task, guides the gripper by visual feedback, and checks
progress. Deterministic code handles inverse kinematics, safe motion, and
replay of demonstrated object interactions. \crane{} needs only a single
wrist-mounted camera, with no external cameras, depth sensor or camera
calibration. It needs only one demonstration per object, and it takes all
of its safety limits from a short hand-guided recording of the robot's
workspace. Because nothing is learned for a specific scene, the system can
be moved to a new location or transferred to another robot without
retraining. We evaluate \crane{} on tasks from the VLA-REPLICA benchmark
on the SO-101 arm, following its protocol, and compare against published
results for fine-tuned VLAs. Over the benchmark's ten tasks, \crane{}
succeeds in 120 of 150 trials (0.80), compared with 0.53 for the best
fine-tuned VLA, and it scores highest on nine of the ten. The same code,
prompts and model run on a second SO-101 arm with a different wrist camera,
and succeed there in 27 of 35 trials on seven shared tasks, against 82 of 105
on the first arm. Moved to a kitchen counter without
repeating any of its setup, the second arm succeeds in 41 of 50 trials (0.82), against
65 of 80 (0.81) at its first site. Our code and setup instructions are available at \url{https://github.com/sunnyraj10411/CRANE}
\end{abstract}

\section{Introduction}

Vision-language-action (VLA) models have become a popular approach to
robot manipulation. They map camera images and a natural-language
instruction directly to motor commands, so one policy can in principle
carry out many tasks from a text prompt~\cite{oxe2024,octo2024,kim2024openvla,black2024pi0}. This flexibility has
a cost. VLAs are trained or fine-tuned on demonstrations collected for a
particular robot, camera arrangement and scene, and they often degrade
when any of these change~\cite{heo2026anycamvla,lee2026space,zha2026lap}. A policy trained in one location may
fail when the robot is moved to a new table, new lighting or a new camera
position. Adapting it usually means collecting new demonstrations and
retraining, which takes time, compute and expertise that many labs and
most end users do not have.

Recent low-cost benchmarks make these limits concrete. VLA-REPLICA
evaluates state-of-the-art VLAs on the affordable SO-101 arm, with 50
teleoperated demonstrations for each of its ten
tasks~\cite{vlareplica2026}. Even after this fine-tuning, the best model,
$\pi_{0.5}$, averages 0.53 success on in-distribution scenes and 0.39 on
out-of-distribution scenes~\cite{vlareplica2026}. To
reproduce results at a second site, the authors had to calibrate the
cameras so their views matched the originals and map the policy's outputs
onto the new arm. The policies are tied to a specific embodiment and
viewpoint.

\begin{figure}[t]
\centering
\includegraphics[width=\textwidth]{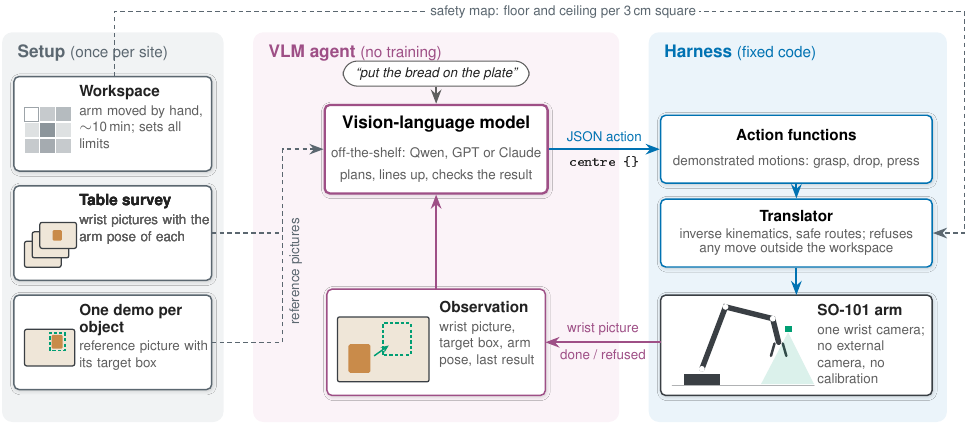}
\caption{\crane{} overview. Setup (gray) is done once per site or robot: a
hand-guided workspace recording that sets every safety limit, a table survey of
wrist pictures with their arm poses, and one demonstration per object. At each
step the VLM (purple), used without any training, reads the task prompt and an
observation (the wrist picture with its target box, the arm pose and the result
of the last action) and returns one JSON action. Fixed code (blue) carries it
out: demonstrated motions, inverse kinematics and safe routing by the
translator, which checks every route and refuses any move outside the recorded workspace.}
\label{fig:overview}
\end{figure}

We take a different approach. Rather than training a policy, we put a
general-purpose vision-language model (VLM) in charge of the robot through
an agent \emph{harness}. Inspired by Tufa Labs' Duck harness for
ARC-AGI-3~\cite{tufaduck2026,arcagi3}, \crane{} changes the problem into a
form a pretrained model already handles well. The harness hides
joint-level control behind a small set of high-level functions. The VLM
plans the task, decides where the gripper should go and checks progress in
the camera image. Deterministic code handles inverse kinematics, safe
motion and replay of demonstrated object interactions (Figure~\ref{fig:overview}).
Figure~\ref{fig:teaser} shows one run.

\crane{} is designed to make capable manipulation easy to deploy:
\begin{enumerate}
  \item \textbf{One demonstration per object, no training.} A new object
  is taught with a single recorded demonstration, which the
  robot performs mostly by itself; only a new kind of motion needs a short
  piece of code. The VLM uses it as a visual reference
  for what success looks like. No model weights are updated.
  \item \textbf{Robust to scene changes and transferable between robots.}
  Nothing is learned for a particular scene, so moving the robot needs no
  retraining, at most a roughly ten-minute hand-guided workspace recording
  and an automatic table survey. We show that the same harness transfers
  between two SO-101 arms with different wrist cameras, and test it at a second
  site (Section~\ref{sec:site}).
  \item \textbf{One wrist camera, no calibration.} The robot sees only
  through an inexpensive wrist-mounted camera. There is no external
  camera, depth sensor or calibration step.
  \item \textbf{Safety by construction.} All motion limits come from the
  hand-recorded workspace. The robot refuses any move outside the region a
  person has demonstrated to be safe, whatever the VLM requests. The limits apply to the
  jaw tips, not to every part of the arm.
\end{enumerate}

The single-camera design matters in practice. Each additional fixed camera
needs space, a mount and an experienced user to place it. Fixed cameras
also get bumped out of alignment, after which a learned policy may need
its camera position restored or the model retrained. A wrist camera moves
with the gripper, so there is no external viewpoint to keep aligned. The
design has two drawbacks. A single camera cannot sense depth, and it is
largely blocked while the gripper holds an object. We address both by
assuming objects rest on a work surface whose height is known from the
workspace recording, and by locating every target before the grasp
(Section~\ref{sec:onecam}).

We evaluate \crane{} on all ten tasks of the VLA-REPLICA benchmark, in
distribution. We follow its success criteria and its protocol of five scenes
and three rounds per task, and we compare against its published VLA results.
\crane{} succeeds in 120 of 150 trials ($0.80$), against $0.53$ for the best
fine-tuned policy, and scores highest on nine of the ten tasks; the exception
is folding a towel, where two fine-tuned policies succeed every time.

\section{Related Work}
\label{sec:related}

\paragraph{Vision-language-action models and per-robot adaptation.}
Generalist VLA policies are pretrained on large multi-robot datasets such as
Open X-Embodiment~\cite{oxe2024} and then adapted to each new
setup. Octo~\cite{octo2024}, OpenVLA~\cite{kim2024openvla}
and $\pi_0$~\cite{black2024pi0} are all deployed in this way.
OpenVLA, for example, adapts to a new Franka setup by fine-tuning on 10 to 150
demonstrations per task, with low-rank adaptation matching full fine-tuning
at about 10 to 15 GPU-hours~\cite{kim2024openvla}. The same practice holds
on the low-cost SO-101 arm. SmolVLA~\cite{shukor2025smolvla}
targets such hardware, and several studies fine-tune VLAs on teleoperated data
from the target
arm~\cite{omaisan2025lora,yu2026so101bench}.
VLA-REPLICA~\cite{vlareplica2026} makes the comparison systematic: it
collects 50 demonstrations per task, trains every method for 40K steps,
and still reports in-distribution success on bread on plate ranging from
0.13 to 0.93 across methods. Zero-shot transfer of a VLA to a robot it was
not trained on is rare. The authors of LAP report that open VLAs reach zero
success on three unseen arms, while their language-action pretraining
reaches just over $50\%$~\cite{zha2026lap}. They also note that even a
changed gripper or wrist camera usually forces adaptation.

\paragraph{Transfer between robots and cameras.}
Differences between robots matter even when the robots are the same model.
Replaying one trajectory on a second Franka FR3 gave five times the tracking
error of the original unit, and a policy trained on the first unit fell from
$98\%$ to $18\%$ success on the second; a policy built with an action adapter
reached $84\%$ there~\cite{lee2026space}. A study of a 96-robot fleet likewise attributes
instance-level differences to hardware, calibration and execution, and
evaluates on held-out units~\cite{yu2026fleet}. Earlier work conditioned a
policy on an encoding of the hardware~\cite{chen2018hardware}
or aligned representations across robots that differ in kinematics, camera
viewpoint and end effector~\cite{yang2023polybot}. Camera
changes are especially costly. As the external camera is shifted further, $\pi_{0.5}$ falls
from $92.4\%$ to $45.0\%$ success in simulation, and wrist-camera shifts are
worse; synthesizing the training view at test time recovers most of the
loss~\cite{heo2026anycamvla}. Cross-painting one robot into another's images
transfers a policy from a Franka to a UR5, but it needs both robots' models
and calibrated cameras, its success falls as the camera moves, and it does not
consider changes of background~\cite{chen2024mirage}. Conditioning on camera
geometry~\cite{jiang2025camera}, novel-view
synthesis~\cite{tian2024viewinvariant} and separating
embodiment-specific kinematics from the interaction
itself~\cite{wang2026kite} are further remedies. All of these
address learned policies, and all add data, training or image correction.
\crane{} addresses the same kind of change, a second unit with a different
wrist camera, with per-unit setup files and no learning at all.

\paragraph{Foundation models as robot controllers.}
A parallel line of work drives robots with frozen language and
vision-language models, so that no robot data is trained on. The model can
write code against perception and motion
primitives~\cite{liang2023cap}, compose 3D value maps for a
motion planner~\cite{huang2023voxposer}, choose keypoints
and waypoints marked on the image~\cite{liu2024moka}, split
the work among several VLM agents~\cite{wang2024wonderful},
predict actions from in-context examples~\cite{yin2024incontext}, or verify and replan as it goes~\cite{guo2026planar}.
Most of these systems find objects with fixed external cameras, often with depth and known
camera geometry. MOKA lifts its keypoints to 3D with a depth image and the camera's
intrinsic and extrinsic parameters~\cite{liu2024moka}, and the in-context approach assumes a
calibrated RGB-D camera~\cite{yin2024incontext}. If such a camera is moved, it has to be calibrated again.

The closest design to \crane{} is MotorMind~\cite{li2026motormind}, in which
one frozen VLM issues parameterized mid-level actions and a deterministic,
robot-specific controller carries them out. It reaches about $95\%$ success
on a real xArm6 without task-specific demonstrations or fine-tuning. It triangulates its targets
from fixed camera views, and it does not discuss camera calibration, the effort needed to set up a new
robot or any transfer between cameras. \crane{} needs no camera calibration. Its only camera moves
with the gripper, so there is no external camera whose position must be known, and the VLM lines
each object up with a demonstration picture from the same camera instead of computing its 3D position.
Only the way the camera sits on the gripper must stay the same; if it changes
noticeably, the demonstrations are recorded again. This is cheap, one demonstration per object and no
retraining, whereas fine-tuning a VLA takes many demonstrations and hours of
GPU time~\cite{kim2024openvla}. We test the same harness, prompts and VLM on two
physical units with different wrist cameras, and we list the setup steps that each of the two units needs.

\paragraph{Uncalibrated visual servoing.}
Centering the object in the wrist picture without a calibrated camera is a
form of uncalibrated visual servoing, in which the image Jacobian is
estimated online from observed motion~\cite{hosoda1994versatile}, for example with
Broyden updates~\cite{jagersand1997uncalibrated}. \crane{} applies the Broyden update (Section~\ref{sec:centring}), but to
a $2\times2$ Jacobian of moves in the gripper's own frame, with the image
positions supplied by the VLM's outlines instead of by a feature tracker.

\section{Method}
\label{sec:method}

\subsection{\crane{} harness}
The \crane{} name and design are inspired by the Duck harness, which Tufa Labs built for
the ARC-AGI-3 challenge~\cite{tufaduck2026}. The Duck turns frame-by-frame game
play into coding. \crane{} turns robot manipulation into high-level visual
decisions. The VLM plans the task, decides where the gripper should go,
and checks progress in the wrist-camera image, through a small set of
function calls. These functions handle inverse kinematics and safe motion
inside the recorded workspace, and they replay object interactions
captured in the one demonstration per object. The VLM never outputs joint
angles.

\subsection{Overview and per-unit setup}
\label{sec:setup}
\crane{} has three parts (Figure~\ref{fig:overview}). A \emph{translator}
turns Cartesian targets for the jaw tips into joint motion and refuses any
target or route outside the recorded workspace (Sections~\ref{sec:workspace}
and~\ref{sec:translator}). An \emph{agent loop} shows the VLM the wrist
picture and the robot's state at each step and carries out the one action
it returns (Section~\ref{sec:loop}). A set of \emph{demonstrated actions}
replays the motion recorded for each object (Section~\ref{sec:demos}). The
code, prompts and settings are the same on every unit. What belongs to one
unit is captured in the short setup of Table~\ref{tab:setup}, which is done
once per robot and repeated, in part, when the robot or the table is moved.
No step trains or fine-tunes a model.

\begin{table}[tb]
\centering
\small
\caption{Per-unit setup. Each step writes a small file that only that unit
uses; none of them updates model weights. Times are approximate, for
one person.}
\label{tab:setup}
\begin{tabular}{p{0.27\textwidth}p{0.46\textwidth}p{0.17\textwidth}}
\toprule
Step & What it captures & Redo when \\
\midrule
Servo calibration (LeRobot) & joint zero points and ranges & new robot \\
Rest and down poses & a folded rest pose; the hand-held ``pointing down'' pose & new robot \\
Wrist-roll offset & where the wrist servo's one-turn seam lies (Section~\ref{sec:transfer}) & new robot \\
Workspace recording & safe region, floor height per square, ceiling, joint ranges (${\sim}10$~min) & less free space or new surface height \\
Survey sweep plan & rings the wrist camera sweeps over the safe region (automatic) & workspace changed \\
One demonstration per object & wrist picture, target box and motion parameters & new object or new robot \\
\bottomrule
\end{tabular}
\end{table}

\subsection{Safe workspace recording}
\label{sec:workspace}
\begin{figure}[!tbp]
\centering
\setlength{\tabcolsep}{3pt}
\begin{tabular}{cc}
\includegraphics[width=0.44\textwidth]{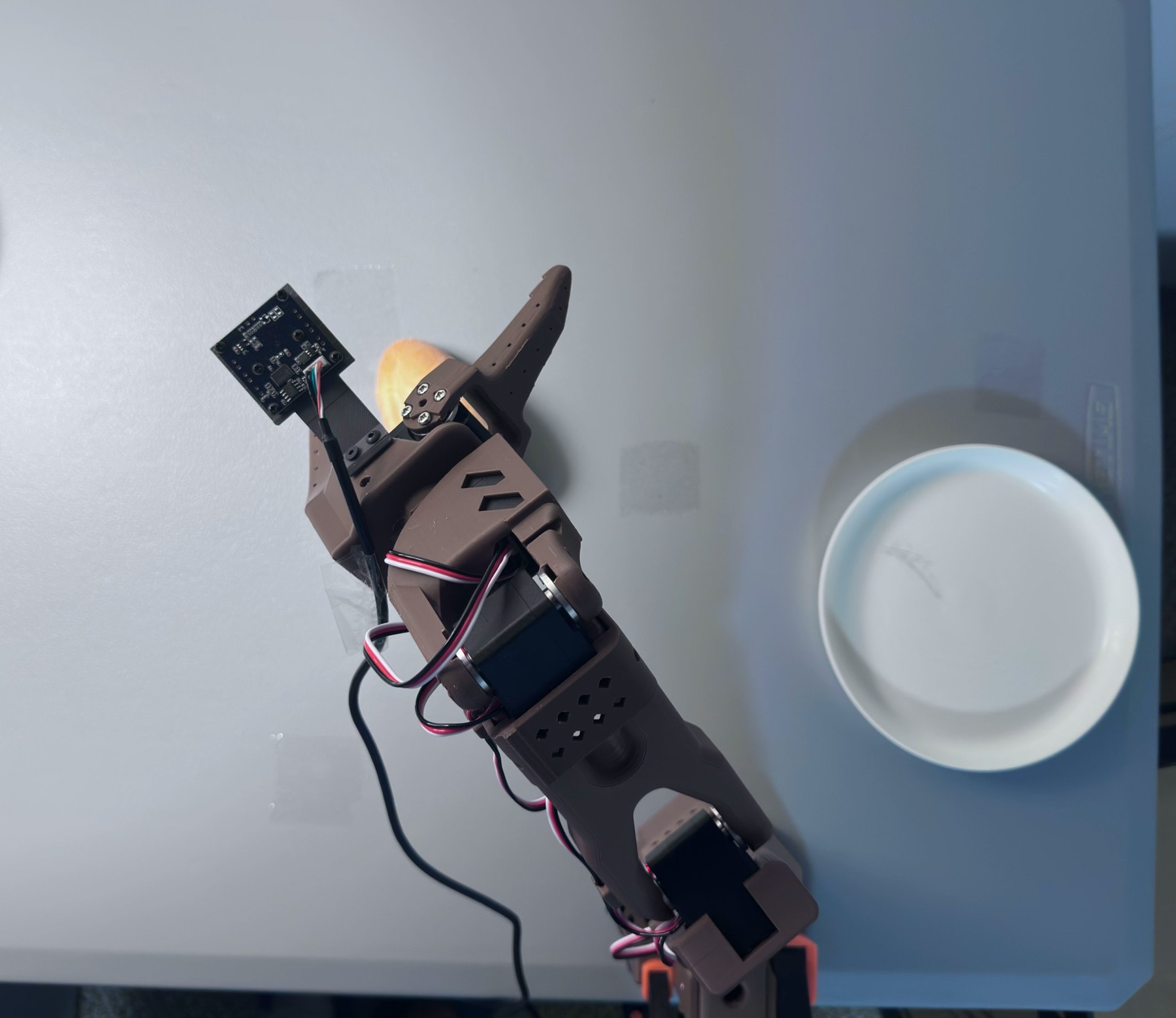} &
\includegraphics[width=0.44\textwidth]{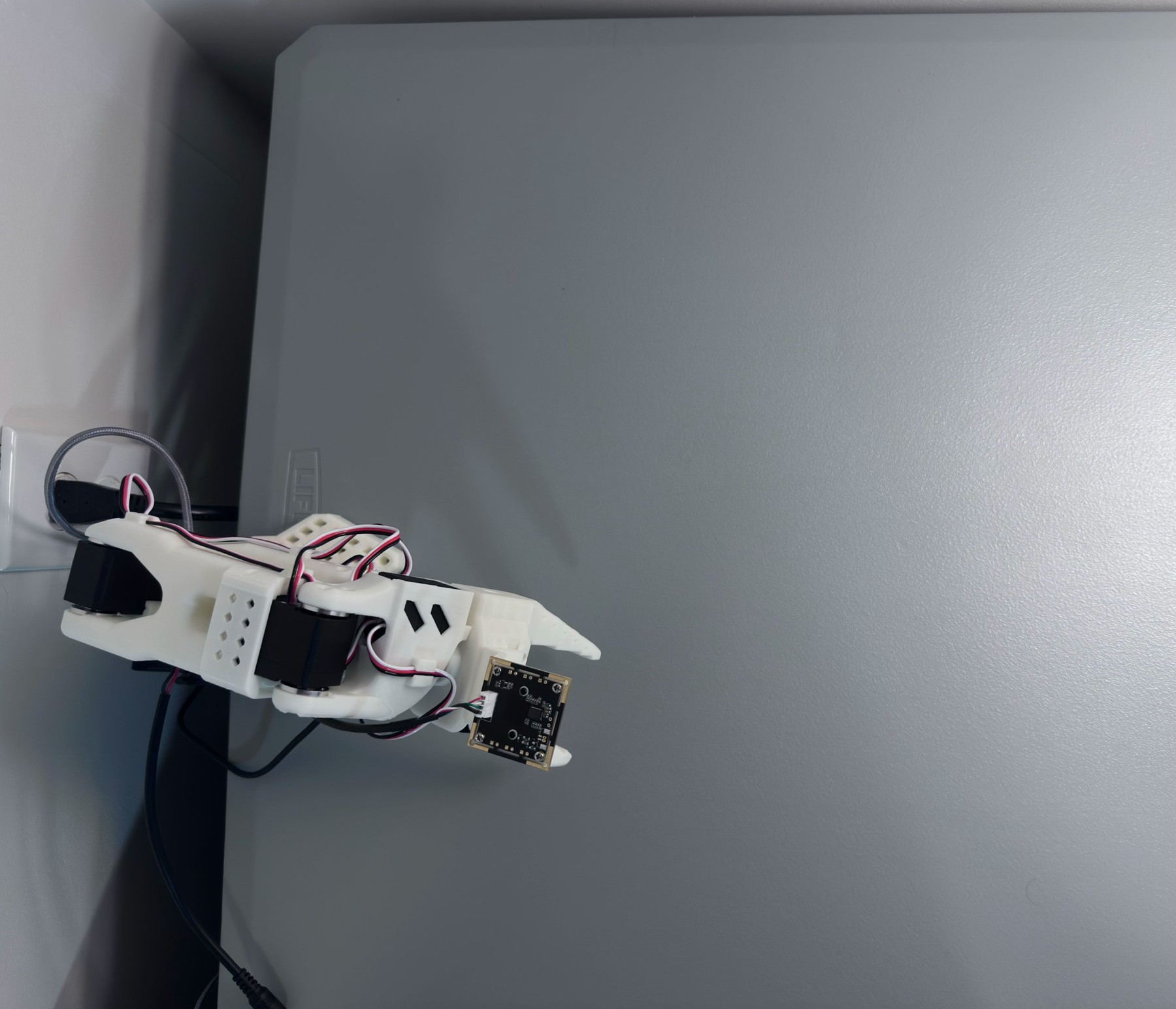} \\
\small (a) Brown unit, set up for bread on plate & \small (b) White unit \\[4pt]
\includegraphics[width=0.48\textwidth]{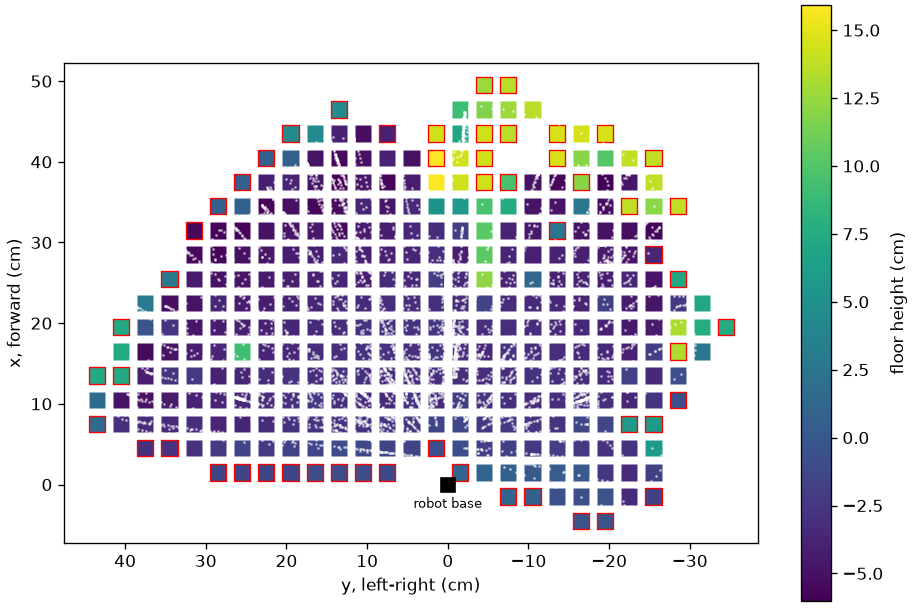} &
\includegraphics[width=0.48\textwidth]{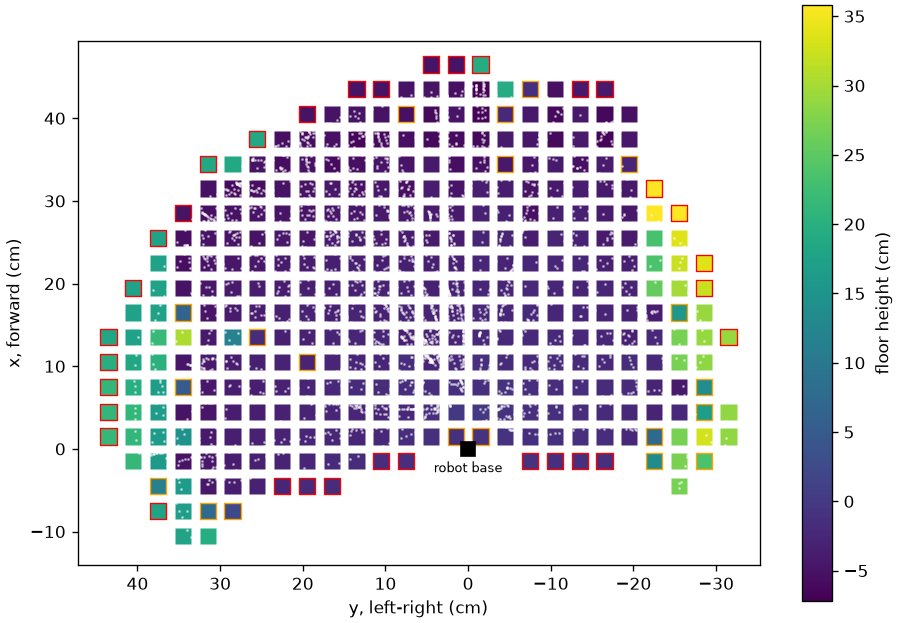} \\
\small (c) Brown unit: recorded workspace & \small (d) White unit: recorded workspace \\
\end{tabular}
\caption{The two SO-101 units used in this work, seen from above, and their
recorded workspaces. (a) The brown unit, 3D-printed and assembled locally
with $7.4$~V servos and a screwed-on camera mount. (b) The white unit, bought assembled from Seeed Studio,
with $12$~V servos and a slide-in camera mount. The two wrist cameras are
different models, mounted differently: the white unit's has a wider field of
view, and the two point at different angles relative to the gripper. Both
units run the same code, prompts and VLM. (c, d) Each square is $3$~cm and is colored by
its floor, the lowest height recorded in it, in the robot's own frame
($x$ forward, $y$ to the left, base at the origin). Blank squares are unsafe.
Squares outlined in red are gaps filled between strokes with the highest
neighboring floor; squares outlined in orange (white unit only) were filled
by interpolation. High floors mark places where the arm was kept high
during recording, and the robot stays as high there.}
\label{fig:units}
\end{figure}

Safety comes from a single rule: wherever a person has moved the jaw tips is
safe, and everywhere else is not. With the motors limp, the person guides
the arm by hand for about ten minutes, sweeping the jaw tips over every area
the robot may use, touching the table where objects may be picked up, and
keeping the arm high over obstacles such as a bin. Figure~\ref{fig:units}(c, d) shows the resulting maps for our two units. The forward kinematics of
every recorded joint reading gives a jaw-tip position. The table plane is
divided into squares of $3$~cm. A square $c$ counts as recorded when it holds
at least two points, and its floor $f(c)$ is the lowest height recorded in
it. A square that is not recorded but has at least three recorded neighbors
among its eight is filled in, with the highest of their floors, which closes
small gaps between strokes without letting the safe area grow outward. An
option fills wider gaps (up to three squares between recorded ones along a
row, column or diagonal) with an inverse-distance-weighted floor; the default
is the cautious fill. The ceiling $z_{\max}$ is the highest point recorded,
and the range of each joint is the range seen in the recording, less a
$2^\circ$ margin.

A target $p=(x,y,z)$ for the jaw tips, at distance $r=\sqrt{x^2+y^2}$ from
the base axis, is allowed only if three conditions hold:
\begin{equation}
r_{\min}\le r\le r_{\max},\qquad c(p)\ \text{is recorded or filled},\qquad
f\big(c(p)\big)+\delta\le z\le z_{\max},
\label{eq:safe}
\end{equation}
with $r_{\min}=9$~cm, $r_{\max}=40$~cm, and a clearance $\delta=3$~cm for
ordinary moves. Only the final descent of a grasp uses $\delta=0$, down to
the recorded floor. An obstacle therefore needs no model of its own: if the
arm was kept above the bin while recording, the floor there is the bin's rim,
and the robot stays above it too. Squares recorded well above the table are
also reported to the VLM as \emph{raised areas}, because they are usually
containers or other tall objects.

\subsection{The translator: motion inside the recorded workspace}
\label{sec:translator}
The translator moves the jaw tips along straight lines, planned as waypoints
every $5$~mm. Every waypoint must satisfy Eq.~\eqref{eq:safe}, its inverse
kinematics must reach it within $5$~mm, no joint may leave its recorded range,
and no joint may jump more than $8^\circ$ between neighboring waypoints.
A move longer than $5$~cm first rises to $10$~cm above the highest floor
along the way, crosses, and then descends. If any part of the route fails a
check, nothing moves, and the reason (for example ``too low, 1.2~cm above
the lowest recorded height here'') is returned as text to the VLM. Where
the straight route fails, other routes are tried in turn (one joint-space move;
up, across and down; or through a pose above the ready pose), with every
interpolated pose checked in the same way.

Inverse kinematics is solved numerically for the four pan and pitch joints
by damped least squares on the forward kinematics of the arm's URDF, with
the wrist roll held. The VLM gives positions but normally not the gripper's
direction: the translator points the gripper as close to straight down as
the arm can reach at the target, up to $60^\circ$ from vertical, with room to
move forward. Straight down is computed from the arm's kinematic model, not
from the hand-taught down pose, which on our arms leans by about $4^\circ$.

During execution the arm is commanded at $30$~Hz at $3$~cm/s. The
translator stops and holds the arm where it is if the jaw tips fall more
than $3$~cm behind the command, or a joint more than $10^\circ$; if a joint's
load rises suddenly past a limit (a collision); or if it exceeds a hard limit
at any time. A move counts as done only within $1.5$~cm of its target. A
small correction for gravity sag, learned from the tracking error of earlier
moves, is added to the joint commands. While the gripper holds an object, all
moves run at half speed so that the loaded arm keeps up with its commands.

\subsection{Table survey}
\label{sec:survey}
At the start of a task, the wrist camera sweeps over the whole safe region in
one continuous motion, along arcs around the base $8$~cm apart (from $16$~cm
out, within $75^\circ$ of straight ahead), $20$~cm above the table and at
least $5$~cm above any raised area. The gripper points down on the inner arcs
and is tipped up to look out across the table on the outermost one. The sweep is planned once
per workspace and saved; each survey replays it, recording the video
together with the servo positions of every frame. From the video, $24$
frames spread evenly along the camera's path are shown to the VLM, each
labeled with the gripper's position and its tilt from straight down. The
VLM returns the objects the task needs, with each one's role (pick,
destination or obstacle), an estimated position, the pictures it appears in
and the one picture that shows it best, and it names the demonstrations the
task needs. Its position estimates are treated only as estimates. To reach an
object, the arm returns to the exact joint pose from which its best picture
was taken, so that the object is in view where the survey saw it, and the
VLM then guides the gripper from the live picture. A new survey is allowed
only after one of the robot's own actions has moved an object.

\subsection{One demonstration per object}
\label{sec:demos}
\begin{figure}[t]
\centering
\setlength{\tabcolsep}{3pt}
\begin{tabular}{cc}
\includegraphics[width=0.40\textwidth]{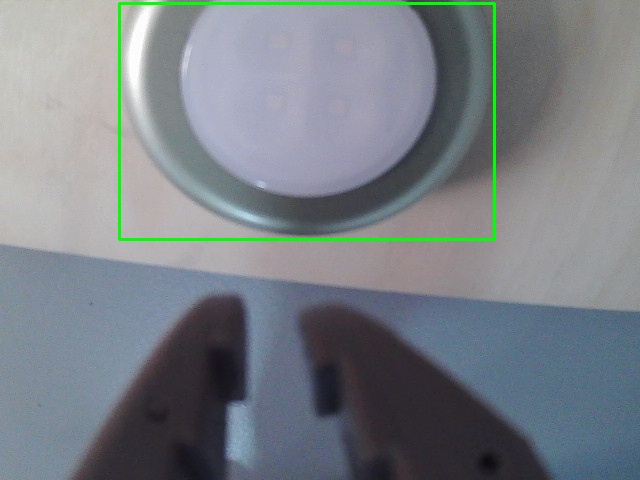} &
\includegraphics[width=0.40\textwidth]{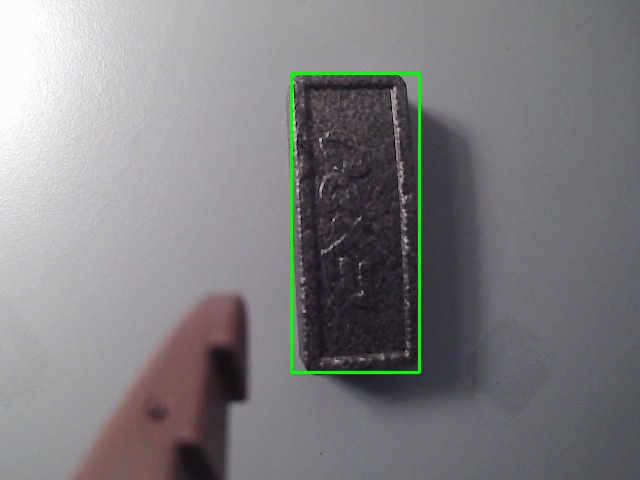} \\
\small (a) push: button & \small (b) largepick: duster \\
\end{tabular}
\caption{Two demonstration pictures from the wrist camera, with their target
boxes (green). Each is the only example of its object that \crane{} is
given. At run time the box is drawn on every wrist picture, and the VLM
moves the gripper until the object's outline fills it; the jaws visible at
the bottom of the picture appear in the same place at run time, because the
camera is fixed to the gripper and moves with it.}
\label{fig:demos}
\end{figure}

Each object is taught once, by one demonstration of one action
(Table~\ref{tab:demos}). A demonstration records what the object looks like
from the wrist camera just before the action, a box drawn around it in that
picture (the \emph{target box}; Figure~\ref{fig:demos}), and the few numbers that the action's motion
needs, such as the distance along the gripper at which the jaws closed. In
most demonstrations the robot itself performs the action while it is being
taught, so the robot's own sag and grasp are part of what is stored: the
person only places the object, or holds the tool, where the robot asks. At
run time the target box is drawn on every wrist picture. When the object's
outline matches the box, in place and size, the gripper stands where it stood
in the demonstration, and the demonstrated motion can be replayed from there.
Because the camera moves with the gripper, this match does not depend on the
direction from which the object is approached.

\begin{table}[t]
\centering
\small
\caption{Demonstrated actions. Each object is taught with one demonstration
of one of these. ``Mark first'' actions save the destination pose before
anything is picked up, because a held object blocks the wrist camera.}
\label{tab:demos}
\begin{tabular}{p{0.19\textwidth}p{0.52\textwidth}p{0.19\textwidth}}
\toprule
Action & Motion replayed after the outline matches the box & Used for \\
\midrule
pick & forward along the gripper to the demonstrated closing point (stopping early on contact), close, back out $3$~cm, lift $6$~cm, check the hold & blocks, small objects \\
largepick & from the demonstrated view pose, the arm finds a reachable grip point near the estimate, descends vertically to the grip height, closes, lifts straight up & bread, duster \\
sidepick & lined up from above; back off, lower, turn the gripper near level, go straight in, close, lift & pepper bottle \\
place (mark first) & carry the held object back to the marked pose and release at the demonstrated height above the target & stacking \\
drop (mark first) & carry the held object back to the marked pose above the opening and release & plate, box \\
rub (mark first) & lower the held tool until it touches, then level strokes of the demonstrated length & erase whiteboard \\
fold & mark one place on the towel's edge or corner, pinch the matching one, carry it over in an arc, release it $1$~cm above the mark & towel \\
open door & from in front of the handle, turn the wrist, go straight in, close on the bar, pull down and back along the door's arc about its hinge, hold $20$~s, let go, back off & oven \\
push & press straight down the demonstrated depth, less on resistance, and return & button \\
shake & turn the wrist back and forth with the held object & pepper \\
\bottomrule
\end{tabular}
\end{table}

\subsection{Action set and the VLM loop}
\label{sec:loop}

\begin{figure}[t]
\centering
\includegraphics[width=\textwidth]{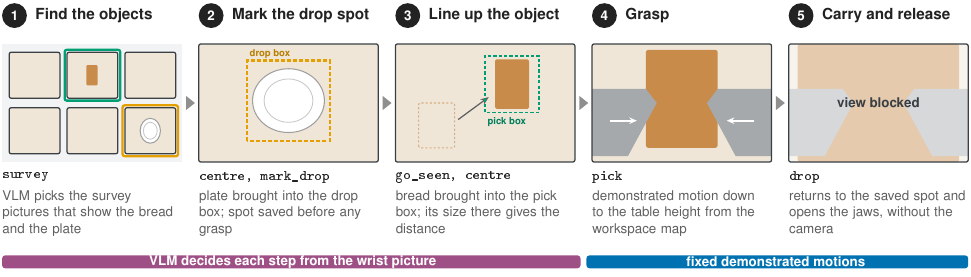}
\caption{How \crane{} runs a pick-and-place task (VLA-REPLICA's bread on
plate). (1) The VLM picks the survey pictures that show the objects. (2) It
centers the plate in the drop box and saves that spot, before any grasp,
because a held object blocks the wrist camera. (3) It returns to where the
bread was seen and brings the bread into the pick box, whose size also gives the
distance. (4) A demonstrated motion grasps it at the table height known from
the workspace recording. (5) The arm returns to the saved spot and releases,
without the camera. Boxes are drawn at their real positions in the wrist
picture.}
\label{fig:pipeline}
\end{figure}

After the survey, \crane{} runs one VLM call per step. Each call sends the
system prompt, which gives the task instruction and describes the arm, the
coordinates, the target box and the actions, together with the following:
\begin{itemize}
\item the current wrist picture, with the target box drawn on it, and the
demonstration pictures of the objects the task uses;
\item the survey's object list and the raised areas of the workspace;
\item the gripper's position, its tilt, whether it holds something, and how
far ahead the demonstrated closing point lies;
\item every action of the run so far with its result, including any refusal
and its reason, and pictures from the start, middle and end of the last motion;
\item a table of how earlier moves shifted the object in the picture
(Section~\ref{sec:centring}), the attempts used of each budget, and a short
note the VLM wrote for itself in an earlier step.
\end{itemize}
Positions are given to the VLM in base-centered cylindrical coordinates: an
angle around the base, a distance out from it and a height above the table.
The VLM replies with a single JSON object holding a one-sentence thought,
its outline of the object in the current picture as a box in image
fractions, and one action with its arguments. A reply that is not valid
JSON is sent back once or twice with a request for only the JSON object;
after three failed attempts the run stops. The actions fall into four
groups:
\begin{itemize}
\item \textbf{Getting near:} \texttt{go\_seen} returns to a survey picture's
pose; \texttt{move\_to} goes to a position; \texttt{look} tilts the camera
in place to search; \texttt{review\_survey} and \texttt{survey} revisit or
repeat the survey.
\item \textbf{Lining up:} \texttt{centre} makes the move that brings the
outline's center onto the box's center; \texttt{approach} moves along the
gripper; \texttt{move\_rel}, \texttt{nudge} and \texttt{rotate} make small
corrections.
\item \textbf{Acting:} \texttt{open}, \texttt{grasp}, the demonstrated
actions of Table~\ref{tab:demos}, as well as \texttt{mark\_drop}, \texttt{mark\_place}, \texttt{drop} and
\texttt{release}.
\item \textbf{Ending:} \texttt{done}, with the VLM's own judgment of success.
\end{itemize}
The VLM never outputs joint angles, and it does not choose the gripper's
direction unless there is a reason to do so.

The controller checks each action before carrying it out, and returns a
refusal with its reason when a check fails. Besides the workspace checks of
Eq.~\eqref{eq:safe}, these checks enforce the procedure of
Figure~\ref{fig:pipeline}. While a survey picture shows the object,
\texttt{move\_to} an estimated position is refused in favor of
\texttt{go\_seen}. While the object is in view with the jaws open,
\texttt{move\_to} and \texttt{move\_rel} are refused in favor of
\texttt{centre} and \texttt{approach}. \texttt{approach} is refused until
the outline is near the box center. A grasp is refused unless the outline in
the same reply is centered on the box (within $25\%$ of the box's size) and
the demonstrated closing point is no more than the demonstration's own
distance (plus $0.5$~cm) ahead. In a drop or
place task, \texttt{done} with success is refused while the gripper still
holds the object. Whether a grasp succeeded is judged by the VLM, not by the
gripper: after every grasp the arm lifts, and the VLM's next reply must say,
from the wrist picture, whether the object is between the jaws. A soft object
such as bread, or the thin rim of a bowl, can leave the jaws almost where
empty jaws stop, so the gripper's position does not tell the two apart. Until
the VLM has answered, no other action is accepted; the held object is pulled
in toward the base and carried at half speed. A run ends when the VLM
calls \texttt{done} or when a budget runs out: at most $150$ VLM calls
(actions), ten grasp attempts, ten place attempts and two surveys.

The client speaks both the OpenAI-compatible and the Anthropic message
formats, so the same harness runs with a locally served open model or a
hosted one by changing one configuration entry. Each reply may use up to
$8{,}000$ tokens. Pictures are sent $512$
pixels wide. Every request and reply is logged, and replies are cached so
that a run can be replayed without the robot.

\subsection{Centering without camera calibration}
\label{sec:centring}
The camera is never calibrated, and its mounting differs between our two
arms. Instead, the controller learns how moves of the gripper shift the
object in the picture, from the VLM's own outlines before and after each
move. For centering it keeps a $2\times2$ estimate $X$ of the image shift
caused by a $1$~cm move of the jaws in the gripper's own frame (across and
along the jaws). Moves in this frame shift the picture the same way at any
tilt or base angle, because the camera is fixed to the gripper. Until $X$ is
known, the first \texttt{centre} makes a small test move along one axis. Once
it is known, each \texttt{centre} moves by
\begin{equation}
v = g\,\big(X^{\top}\big)^{-1} e,
\label{eq:centre}
\end{equation}
where $e$ is the image shift that would put the outline's center on the box
center, $g=0.7$, and $\lVert v\rVert$ is capped at $2$~cm. After each move
$v$ with observed shift $\Delta$, the estimate is corrected along the
direction of that move only, by Broyden's rank-one update, as in uncalibrated visual servoing~\cite{jagersand1997uncalibrated}
\begin{equation}
X \leftarrow X + \frac{v\,(\Delta^{\top} - v^{\top}X)}{v^{\top}v},
\label{eq:broyden}
\end{equation}
which is kept only if the new $X$ stays well conditioned. If the error grows
after a move, $g$ is halved, down to a quarter of its value. The same
measurements, for single-axis moves of any kind, are summarized as a table
in the prompt (``up $+1$~cm moves the object $0.07$ down''), so the VLM can
choose its other moves from measured shifts rather than from its intuition
about cameras.

\subsection{Working with one wrist camera}
\label{sec:onecam}
A single wrist camera has two clear drawbacks, and we design around both.
\paragraph{No direct depth.} One camera cannot measure depth. \crane{}
assumes objects rest on the table or work surface. It takes the height of
that surface around the robot from the hand-recorded workspace, which
stores the lowest safe point at each location. The distance to the object is
judged by matching the object's size in the image to its size in the
object's demonstration, and the final distance is measured by the grasp
itself, which moves forward along the gripper and stops when the jaws meet
resistance.
\paragraph{The camera is blocked while holding an object.} When the
gripper holds an object, the object fills much of the wrist camera's view.
\crane{} therefore plans the motion before it picks anything up. It first
finds the target location (for example, the bin or plate for a drop, the
support block for a stack, or the surface for wiping), lines it up with that
object's demonstration box, and saves the gripper's pose there. Only then
does it grasp the object, carry it back to the saved pose and carry out the
rest of the motion without relying on vision.

\subsection{Moving to a new site or robot}
\label{sec:transfer}
\paragraph{The two units.} Our two SO-101 arms differ in how they were built
and in their wrist cameras (Figure~\ref{fig:units}). The \emph{white} unit
was bought assembled from Seeed Studio; it has $12$~V servos, and its wrist
camera is held in a slide-in mount. The \emph{brown} unit was 3D-printed
locally and assembled by one of the authors from separately purchased $7.4$~V
servos; its wrist camera is screwed on, a mount that tends to loosen over
time, so the camera's angle can drift between sessions. The two cameras
are different models, the white unit's camera has a wider field of view than
the brown unit's, and because of the different mounts the cameras also point
at different angles relative to the gripper. The two units therefore see
the same object at a different size and in a different part of the picture,
and their arms track commands differently. The brown unit's gripper also
cannot close fully.

\paragraph{Bringing up a unit.} To bring up a second unit, a script copies the code, prompts and settings to
a new folder and changes only the serial port, the robot's name and the
camera device. It deliberately copies nothing that describes the first
unit: not its workspace, poses, demonstrations, survey sweeps or cached VLM
replies. The new unit then goes through the setup of Table~\ref{tab:setup}. Figure~\ref{fig:units} shows our two units and their recorded workspaces, which differ in extent and in where the floor is high.
Two hardware details differ between units and are captured in that setup.
First, the wrist-roll servo measures only one turn, and a commanded rotation
cannot cross its seam; where the seam falls depends on how the servo was
assembled. A small script places the seam away from every wrist angle the
harness uses (rest, normal grasp, $\pm45^\circ$ of rotation and the shaking
motion) by writing the servo's homing offset, and records the offset so that
the kinematic model is unchanged. Second, the side on which the wrist cable
runs sets the direction of the shaking motion, which is a per-unit setting.
The VLM, the prompts and the code are not changed, and no model is trained.
Moving a unit to a new table needs at most a new workspace recording and sweep
plan, and neither if the new place has at least as much free space and the same
surface height relative to the base (Section~\ref{sec:site}); its demonstrations remain valid as long as the objects and the
gripper are unchanged.

\enlargethispage{1.5\baselineskip}
\section{Experiments}
\label{sec:exp}

\subsection{Setup and protocol}
We follow VLA-REPLICA's protocol~\cite{vlareplica2026}: five scenes and
three rounds per task (15 trials), with its success criteria, including
the arm returning to its home position. Because rates are counts out of
15, each rate is a multiple of $1/15\approx0.067$.

\paragraph{VLM and hardware.} \crane{} uses Qwen4-35B-A3B, an open-weight
mixture-of-experts vision-language model with 35B parameters in total, of
which about 3B are active per token. It is used as released, with no
fine-tuning, and with the same prompts, picture size, reply limit and low
reasoning effort in all trials. Trials used either a 6-bit quantized copy on our own
workstation, served by llama.cpp in about $31$~GB of GPU memory, or the same
model hosted by OpenRouter. Over the 15 bread-on-plate trials on the
brown unit, a trial took a median of 10.6 minutes and 24 VLM calls, or about
28 seconds per call including the arm's motion. Across the ten tasks, the
median time per trial ranged from 4 to 15 minutes. Objects were placed 20 to
35~cm from the base. The oven's handle was 30 to 39~cm from the axis the base
turns about, at angles from $-16^\circ$ to $+68^\circ$.
Table~\ref{tab:instr} lists the instruction given for each task, and
Table~\ref{tab:hw} compares the hardware cost with that of VLA-REPLICA.

\begin{table}[!h]
\centering
\footnotesize
\caption{The final instruction given to \crane{} for each task, with typing mistakes
corrected; $n$ = 2, 3 or 4. Some trials used a slightly different wording.}
\label{tab:instr}
\begin{tabular}{@{}lp{0.768\textwidth}@{}}
\toprule
Task & Instruction \\
\midrule
1 Bread on plate & ``Pick the bread and put it in the plate.'' \\
2 Bowl on coaster & ``Put the bowl on the coaster, use coaster specific drop.'' \\
3 Stack blocks & ``Stack the red block on top of the green block. Once the block is placed, return to rest, do not retry.'' \\
4 Blocks into box & ``Put all blocks into the box.'' \\
5 Fold towel & ``Fold the green towel in half. Go to the edge of the towel, do not pick from the middle crease.'' \\
6 Open oven & ``Open the oven door. The door closes automatically, do not retry to open it.'' \\
7 Erase whiteboard & ``Find the black doodle, mark it and erase using the duster.'' \\
8 Shake pepper $n$ times & ``Pick the pepper, bring it over the plate and shake it $n$ times, do not mark the plate and do not use drop.'' \\
9 Lift bowl $n$ times & ``Pick the bowl and drop it $n$ times. Keep a count of the number of times the bowl has been picked and dropped, do not pick more than the specified times. Drop the bowl the same place you picked it up.'' \\
10 Press button $n$ times & ``Push button $n$ times. Keep a count of the button pushes so you don't exceed the counter.'' \\
\bottomrule
\end{tabular}
\end{table}

\subsection{An example run}
\begin{figure}[!h]
\centering
\newcommand{\runstep}[3]{\begin{minipage}[t]{0.192\textwidth}\centering
\includegraphics[width=\linewidth]{#1}\\[-1pt]{\scriptsize #2}\\[-3pt]{\scriptsize #3}\end{minipage}}
\runstep{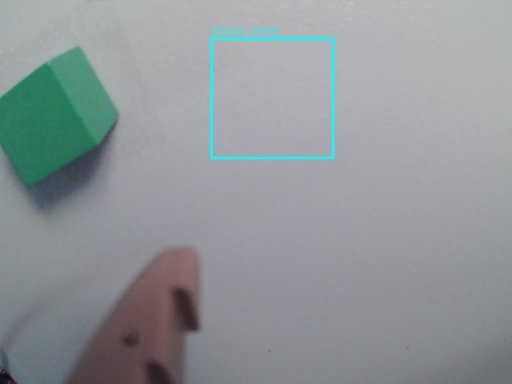}{1. \texttt{centre} on green}{$(+52^\circ, 22, 10)$}%
\hspace{0.007\textwidth}%
\runstep{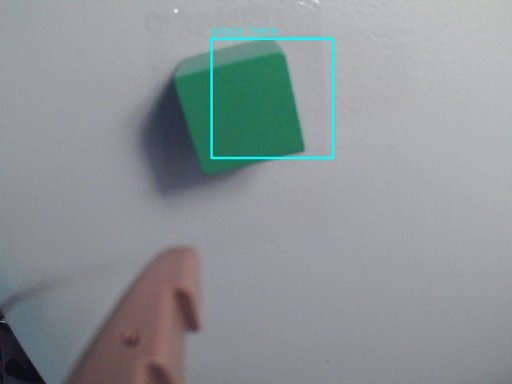}{5. \texttt{centre}}{$(+63^\circ, 22, 10)$}%
\hspace{0.007\textwidth}%
\runstep{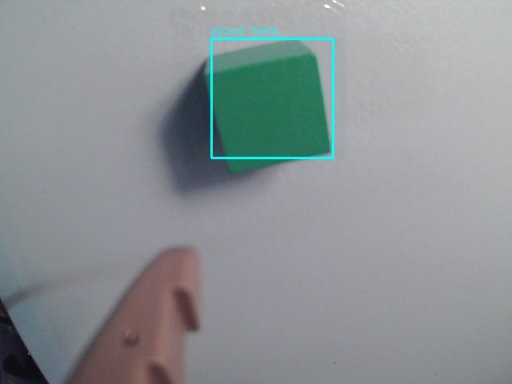}{9. \texttt{mark\_place}}{$(+65^\circ, 22, 10)$}%
\hspace{0.007\textwidth}%
\runstep{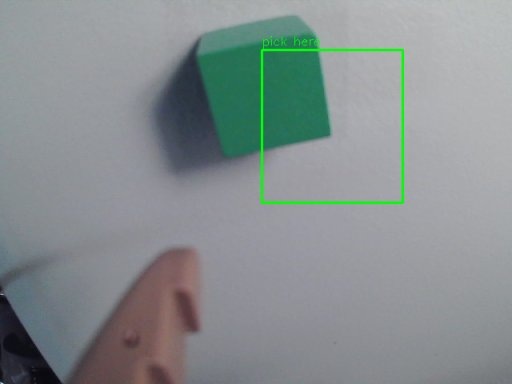}{10. \texttt{go\_seen} 13 (red)}{$(+64^\circ, 22, 10)$}%
\hspace{0.007\textwidth}%
\runstep{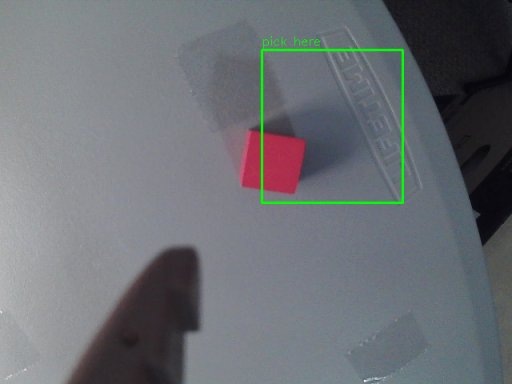}{11. \texttt{centre} on red}{$(-34^\circ, 32, 19)$}\\[5pt]
\runstep{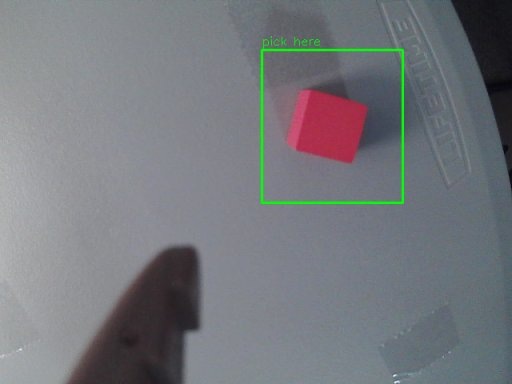}{21. \texttt{approach}}{$(-31^\circ, 30, 17)$}%
\hspace{0.007\textwidth}%
\runstep{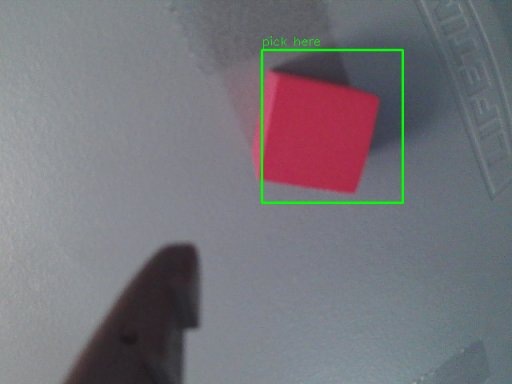}{28. \texttt{centre}}{$(-34^\circ, 30, 10)$}%
\hspace{0.007\textwidth}%
\runstep{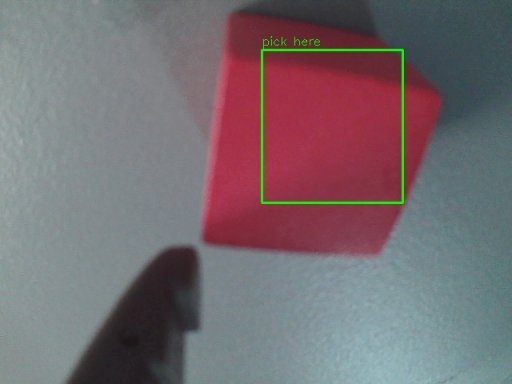}{33. \texttt{grasp}}{$(-36^\circ, 30, 6)$}%
\hspace{0.007\textwidth}%
\runstep{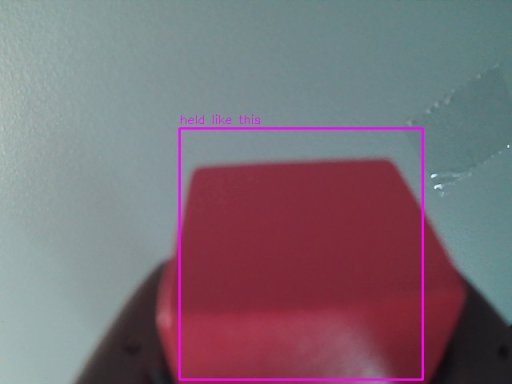}{34. \texttt{place} (holding)}{$(-36^\circ, 23, 12)$}%
\hspace{0.007\textwidth}%
\runstep{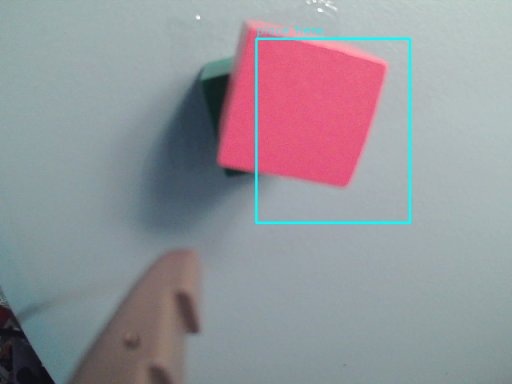}{35. \texttt{done} (success)}{$(+64^\circ, 22, 10)$}
\caption{One run of stacking the red block on the green block, in ten of its 35
steps. Each picture is the wrist picture the VLM saw at that step, with the box
of the demonstration it was working on (cyan: place on the block; green: pick;
magenta: how the held block should sit), followed by the action it chose and where the
gripper was: (angle around the base, distance out in cm, height in cm). The VLM
lines up the green block and marks the place (1--9), returns to the survey pose
where the red block was seen (10), brings the red block into the pick box and up to
its size (11--32) and grasps it (33). It confirms from the picture that the block is
held (34), and the arm carries it back to the marked place and releases it without the
camera; the last picture shows the red block on the green one (35).}
\label{fig:run}
\end{figure}

Figure~\ref{fig:run} shows ten steps of one stacking run. It follows the
procedure of Figure~\ref{fig:pipeline}: the place is marked on the green block
before anything is picked, the red block is reached through the survey picture
that showed it, and the grasp and the placing are replayed from their
demonstrations. The run took 35 VLM steps after the survey, most of them spent lining
up the red block. The arm did not move between steps 12 and 18, because the centering moves
asked for there were refused; the VLM then tried a different move and went on. It
ended the run by reporting success.

\begin{table}[t]
\centering
\caption{Hardware. Prices for VLA-REPLICA are as reported
in~\cite{vlareplica2026}; \crane{} uses the same arm and the same wrist
camera price. Prices have since increased for most components. VLA-REPLICA collects its
training demonstrations with an SO-101 leader arm but does not price it; $^{\ddagger}$we
assume the price of the follower arm. One leader arm can serve several robots, so it is a
cost for the first robot only. \crane{} needs none, because its demonstrations are not
teleoperated. The object set is left out of both totals.}
\label{tab:hw}
\begin{tabular}{lcc}
\toprule
Component & VLA-REPLICA & \crane{} \\
\midrule
SO-101 follower arm & ${\sim}\$200$ & ${\sim}\$200$ \\
SO-101 leader arm (first robot only) & ${\sim}\$200^{\ddagger}$ & --- \\
Top camera (RealSense D455) & ${\sim}\$425$ & --- \\
Wrist webcam & \$13.98 & \$13.98 \\
Light box & \$152.99 & --- \\
\midrule
Total, first robot & ${\sim}\$992$ & ${\sim}\$214$ \\
Total, each further robot & ${\sim}\$792$ & ${\sim}\$214$ \\
\bottomrule
\end{tabular}
\end{table}

\subsection{Results}

Table~\ref{tab:id} shows VLA-REPLICA's published in-distribution success
rates for fine-tuned policies~\cite{vlareplica2026} alongside \crane{}.
\crane{} uses one demonstration per object and no training; the baselines
use 50 demonstrations per task and fine-tuning. We did not run the
benchmark's out-of-distribution variants. Placing the bowl on the coaster and lifting the bowl
need the gripper to close fully on the bowl's thin rim, and folding the towel
on thin cloth, which the brown unit's gripper cannot do
(Section~\ref{sec:transfer}); these three tasks were run on the white unit
instead, marked $^{*}$. The towel we used is green; VLA-REPLICA's in-distribution
towels are pink and yellow.

On bread on plate in distribution, \crane{} on the brown unit succeeded in
all 15 trials (15/15), against $0.93$ for the best fine-tuned VLA,
MolmoAct2, and $0.80$ for $\pi_{0.5}$, both trained on 50 demonstrations of
the task. \crane{} used one demonstration each of the bread and the plate. Trials stopped by a
robot or server fault were repeated.
Over the ten tasks, \crane{} succeeds in 120 of 150 trials ($0.80$), against
an average of $0.53$ for $\pi_{0.5}$, the best fine-tuned VLA. It scores
highest on every task except folding the towel.

\begin{table}[t]
\centering
\small
\setlength{\tabcolsep}{3.5pt}
\caption{In-distribution success rates (15 trials per task). Baselines
from~\cite{vlareplica2026}, Table~4. \dag As printed there; 15 trials
can only give multiples of $1/15$.}
\label{tab:id}
\resizebox{\textwidth}{!}{%
\begin{tabular}{lcccccccccc}
\toprule
Task & ACT & DiT-D & DiT-F & SmolVLA & X-VLA & $\pi_0$ & $\pi_{0.5}$ & MolmoAct2 & GR00T & \textbf{\crane} \\
\midrule
1 Bread on plate        & 0.33 & 0.20 & 0.13 & 0.80 & 0.27 & 0.67 & 0.80 & 0.93 & 0.80 & \textbf{1.00} \\
2 Bowl on coaster       & 0.07 & 0.13 & 0.00 & 0.20 & 0.13 & 0.67 & 0.87 & 0.73 & 0.87 & \textbf{0.93}$^{*}$ \\
3 Stack blocks          & 0.00 & 0.00 & 0.00 & 0.27 & 0.00 & 0.00 & 0.33 & 0.27 & 0.00 & \textbf{0.67} \\
4 Blocks into box       & 0.00 & 0.07 & 0.00 & 0.00 & 0.00 & 0.00 & 0.47 & 0.27 & 0.29\dag & \textbf{0.73} \\
5 Fold towel            & 0.60 & 0.20 & 0.27 & 0.73 & 0.53 & 0.67 & \textbf{1.00} & 0.73 & \textbf{1.00} & 0.80$^{*}$ \\
6 Open oven             & 0.33 & 0.20 & 0.13 & 0.33 & 0.07 & 0.20 & 0.53 & 0.13 & 0.47 & \textbf{0.87} \\
7 Erase whiteboard      & 0.20 & 0.20 & 0.13 & 0.20 & 0.00 & 0.33 & 0.33 & 0.53 & 0.40 & \textbf{0.93} \\
8 Shake pepper $n$ times & 0.27 & 0.07 & 0.00 & 0.00 & 0.20 & 0.27 & 0.33 & 0.13 & 0.20 & \textbf{0.60} \\
9 Lift bowl $n$ times   & 0.33 & 0.00 & 0.00 & 0.20 & 0.07 & 0.20 & 0.40 & 0.13 & 0.07 & \textbf{0.80}$^{*}$ \\
10 Press button $n$ times & 0.00 & 0.00 & 0.00 & 0.20 & 0.00 & 0.20 & 0.27 & 0.00 & 0.13 & \textbf{0.67} \\
\midrule
Average                 & 0.21 & 0.11 & 0.07 & 0.29 & 0.13 & 0.32 & 0.53 & 0.39 & 0.42 & \textbf{0.80} \\
\bottomrule
\end{tabular}}
\par\vspace{2pt}\footnotesize $^{*}$Run on the white unit; the brown unit's gripper cannot close
fully (Section~\ref{sec:transfer}). All other \crane{} results are from the brown unit.
\end{table}

\subsection{Transfer between robots}
Both units run the same code, prompts and VLM; the white unit has only its
own setup (Table~\ref{tab:setup}) and its own one-shot demonstrations, and no
model is trained or fine-tuned for it. On the brown unit, every task run on it follows
VLA-REPLICA's protocol of 5 scenes $\times$ 3 trials, at the benchmark's
positions. On the white unit, each task shared with the brown unit was run five
times, with the objects placed by hand at a different position for each trial,
spread across the workspace and not at the benchmark's positions; the two bowl
tasks and the towel, run only on the white unit, follow the 15-trial protocol.
Table~\ref{tab:transfer} compares the two units.

\begin{table}[t]
\centering
\small
\caption{Transfer between the two units: successful trials out of trials run.
Brown unit: 15 trials per task (5 scenes $\times$ 3, at the benchmark's
positions). White unit: 5 trials per task, each at a different position placed
by hand; the two bowl tasks and the towel, which only the white unit can grip,
follow the benchmark protocol of 15 trials. --- (gripper): the brown unit's
gripper cannot close far enough to hold the object. Both units run the same code, prompts and VLM.}
\label{tab:transfer}
\begin{tabular}{lcc}
\toprule
Task & Brown unit & White unit \\
\midrule
1 Bread on plate        & 15/15 & 5/5 \\
2 Bowl on coaster       & --- (gripper) & 14/15 \\
3 Stack blocks          & 10/15 & 3/5 \\
4 Blocks into box       & 11/15 & 4/5 \\
5 Fold towel            & --- (gripper) & 12/15 \\
6 Open oven             & 13/15 & 4/5 \\
7 Erase whiteboard      & 14/15 & 4/5 \\
8 Shake pepper $n$ times & 9/15 & 2/5 \\
9 Lift bowl $n$ times   & --- (gripper) & 12/15 \\
10 Press button $n$ times & 10/15 & 5/5 \\
\bottomrule
\end{tabular}
\end{table}

On bread on plate the white unit succeeded in all five trials, as the brown
unit did in all fifteen. On stacking, the white unit succeeded in three of five
trials: in one failure the target block sat on a part of the recorded workspace
that was recorded too high, and in the other the placed block toppled off. Pressing the button three times transferred in all five
trials (5/5); shaking the pepper over the plate succeeded in two of five.
Erasing the whiteboard succeeded in four of five; in the failed trial the duster had been
placed too close to the base. Putting the blocks into the box also succeeded in four of
five; in the failed trial only one block was put in, and the other was hard to see in the
wrist picture. The white unit opened the oven in four of five trials;
in the failed one the gripper stopped short of the handle and closed on air. Over these seven
tasks it succeeded in 27 of 35 trials (0.77) and the brown unit in 82 of 105 (0.78).

On the brown unit, \crane{} erased the whiteboard mark in 14 of 15 trials and
pressed the button the requested number of times in 10 of 15, and shook the
pepper over the plate in 9 of 15, against $0.53$, $0.27$ and $0.33$ for the best
fine-tuned VLA on these tasks. We counted a whiteboard trial as a success when the
robot wiped the mark at least twice and at least part of it was erased. This is stricter than
the benchmark, which does not ask for the mark to be erased, but we did not require the eraser
to be put down beside the board. A pepper trial counted when the requested shakes were made over
the plate and the arm returned home; the benchmark also asks for the bottle to be put down to the
left of the plate, and in our trials it stayed in the gripper. A stacking trial counted only
if the block stayed on top until we removed it, and the oven door was held open for about 20~s,
except in one trial noted below; the benchmark asks for about 2~s in both tasks. In the pepper task the weak point was not the
shaking, which always had the requested number of strokes once it began, but a rule of our
controller: once a drop spot is marked, a held object can only be taken there with the drop
action. The failed trials on the brown unit were those in which the bottle, put down on the plate
because of this rule, fell. \crane{} stacked the blocks in 10 of 15 trials (best VLA
$0.33$); in the failed trials the placed block mostly toppled off the target.
It put both blocks into the box in 11 of 15 trials (best VLA $0.47$). In three of the
four failures not every block was picked up within the budget of calls and attempts
(Section~\ref{sec:loop}), and in one a block landed outside the box.
It opened the oven in 13 of 15 trials (best VLA $0.53$). The door closes by itself
once the arm lets go, so it counts as open while the arm holds it, and after the first
trial the instruction told the VLM not to open it again; in one of the two
failures the arm could not reach the pose in front of the handle that its plan
asked for. One of the 13 successes was ended by hand during the hold, after the door
had opened.
On the white unit, \crane{} put the bowl on the coaster in 14 of 15 trials and
lifted the bowl the requested number of times in 12 of 15 (best VLA $0.87$ and
$0.40$). It folded the towel in 12 of 15; here the fine-tuned policies do better,
with $1.00$ for both $\pi_{0.5}$ and GR00T. In two of the three failures the
towel was not folded properly, and in the third the gripper went to the wrong
place and did not fold it at all.

\subsection{Moving to a new site}
\label{sec:site}
\begin{figure}[t]
\centering
\includegraphics[width=0.6\textwidth]{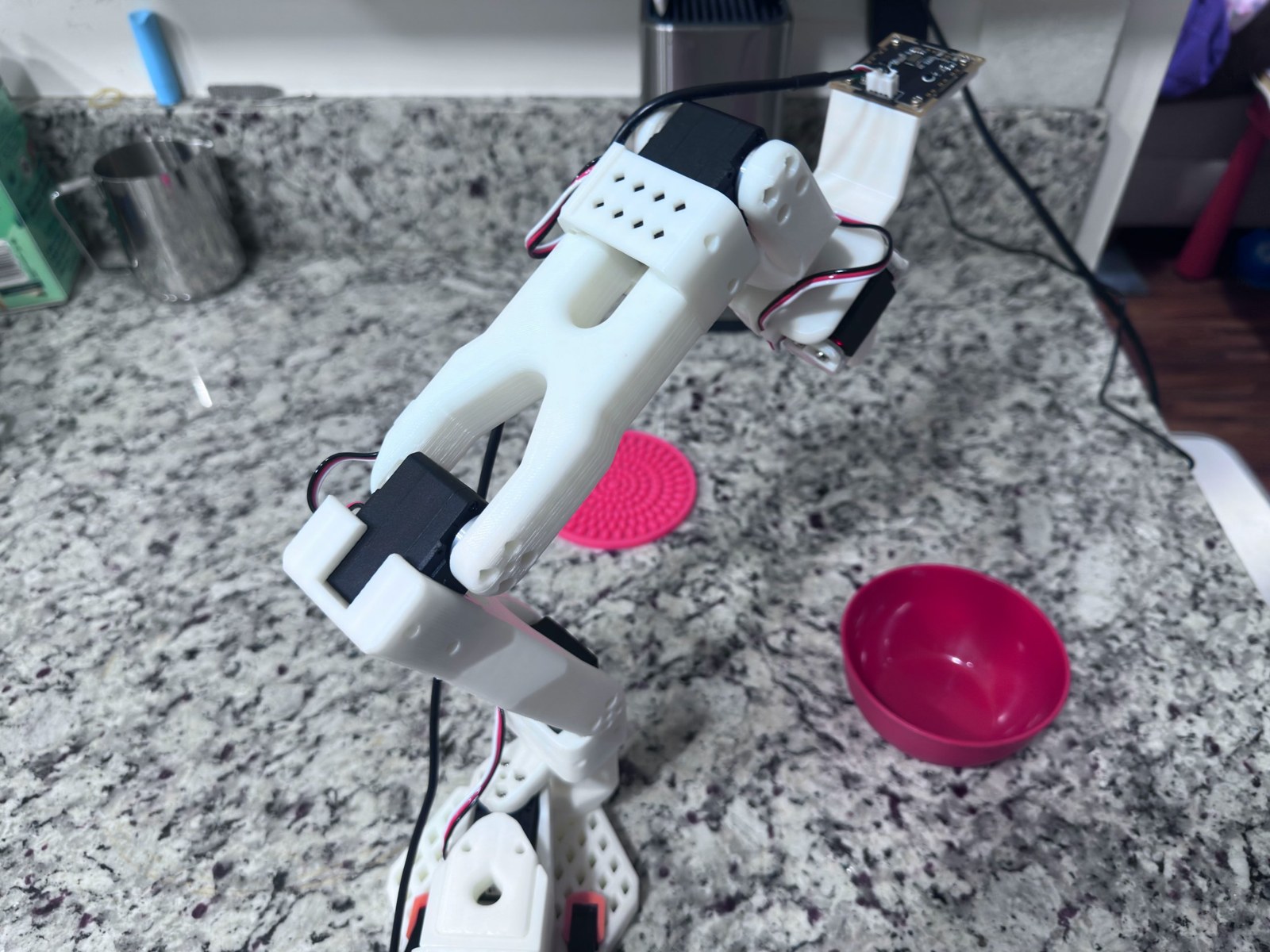}
\caption{The white unit on the kitchen counter, with the bowl and the coaster of
task~2. The speckled stone surface, the lighting and the background are new to the system.}
\label{fig:kitchen}
\end{figure}

We moved the white unit from its table to a kitchen counter (Figure~\ref{fig:kitchen}), a different
surface with different lighting and surroundings. No step of
Table~\ref{tab:setup} was repeated: the workspace recording, survey sweep plan,
demonstrations, code, prompts and VLM were all the ones used at the first site.
The recording could be reused because the counter has more free space around the arm
than the first site, and the arm again stands on the surface it works on, so the
recorded region and heights still hold. A smaller or more cluttered site would need a new
recording. We ran five trials per
task, with the objects placed by hand at a different position for each trial.

\begin{table}[t]
\centering
\small
\caption{The white unit at two sites: successful trials out of trials run. The
demonstrations were recorded at the first site and reused.}
\label{tab:site}
\begin{tabular}{lcc}
\toprule
Task & First site & Kitchen counter \\
\midrule
1 Bread on plate        & 5/5 & 5/5 \\
2 Bowl on coaster       & 14/15 & 5/5 \\
3 Stack blocks          & 3/5 & 2/5 \\
4 Blocks into box       & 4/5 & 3/5 \\
5 Fold towel            & 12/15 & 5/5 \\
6 Open oven             & 4/5 & 4/5 \\
7 Erase whiteboard      & 4/5 & 3/5 \\
8 Shake pepper $n$ times & 2/5 & 4/5 \\
9 Lift bowl $n$ times   & 12/15 & 5/5 \\
10 Press button $n$ times & 5/5 & 5/5 \\
\midrule
Total & 65/80 & 41/50 \\
\bottomrule
\end{tabular}
\end{table}
Table~\ref{tab:site} gives the results at both sites.
Stacking succeeded in two of five trials. In two of the failures, which had the blocks in the
same positions, the run used up its budget of VLM calls; in the third the block toppled.
We suspect that the VLM could not locate the blocks reliably against the speckled counter in
those two runs, but we did not test this separately.
The oven opened in four of five; in the failed trial the gripper had not gone far enough over
the handle and slipped off it. Erasing the whiteboard succeeded in three of five. Both
failures were decisions of the VLM rather than of the motions: in one it judged that it was
making no progress and gave up, and in the other it asked three times for a centering step
that was not allowed at that point. The bowl was lifted three times in every trial of task~9, and the button was pressed three
times in four trials and twice in one.
Shaking the pepper succeeded in four of five trials; in the
fifth the bottle stood too close to the base for the gripper to reach it level.
Putting the blocks into the box succeeded in three of five; in both failures the box had been
marked off-center and a block was dropped outside of the box.

In all, the unit succeeded in 41 of 50 trials in the kitchen (0.82) and in 65 of 80 at the
first site (0.81). With five trials per task the differences on single tasks
are too small to interpret, but overall we saw no loss from the move.
\section{Limitations}
\paragraph{Speed.} \crane{} is slow. The VLM is called at every step, and the
median time per trial ranged from 4 to 15 minutes across the ten tasks. It suits tasks where setup
effort matters more than the speed of each cycle.

\paragraph{Open-loop contact.} The final motions, and everything after a grasp,
run without vision. The camera is blocked while an object is held, so an object
that slips or shifts in the jaws is noticed only afterward. This fits the
failures we saw: stacked blocks that toppled, the pepper bottle that fell and
towels that were not folded properly. Folding is also the one task where the
fine-tuned policies, which react to the cloth during the motion, did better.

\paragraph{The safe region covers only the jaw tips.} The recorded region limits
where the jaw tips may go. It does not check the rest of the arm or anything mounted on
it, so another part can leave the region while the jaw tips stay inside it. We observed
this with the wrist camera, which sticks out from the gripper. Until the check also covers these parts,
free space must be left on every side of the recorded region.

\paragraph{A known, flat work surface.} Heights come from the workspace
recording, so objects must rest on a surface that was recorded, and the
recording must be repeated when the robot moves to a place with less free space or a
different surface height. A square recorded
too high makes the arm stop above the object. Every target must also be visible
before the grasp.

\paragraph{Reach.} The arm has few joints and a short reach, and the
demonstrated motions need particular gripper directions. Each therefore works
only in a band of distances from the base; the oven, for example,
always had to face the base, because the arm
can pull the door only straight toward itself.

\paragraph{New kinds of motion need code.} A new object needs one
demonstration, but a new kind of motion, such as folding or opening a door, was
added as a short action file written for it. \crane{} moves effort from data
collection to a small library of motions; it does not remove it.

\paragraph{Evaluation.} The baselines are published numbers from another
laboratory's robot and objects, not policies we ran side by side. Our trials
were run and judged by one person. The harness and some instructions were
refined while the trials were being run, and no task was rerun with the final
version. Three tasks were run on the white unit because the brown unit's gripper
cannot close fully. With 15 trials per task, or five on the second unit, single
rates are uncertain, and small differences between tasks or units should not be
read as real. We tested one VLM, and only the in-distribution scenes of the benchmark.

\section{Conclusion}
We presented \crane{}, a harness that lets an off-the-shelf VLM control a
low-cost robot arm through a small set of checked, high-level actions. It uses
one wrist camera without calibration, one demonstration per object and a
ten-minute recording of the safe workspace, and it trains nothing. On the ten
in-distribution tasks of VLA-REPLICA it succeeded in 120 of 150 trials, against an
average of $0.53$ for the best fine-tuned policy, and scored highest on nine
of the ten. The same code, prompts and model ran on a second arm with a
different camera, gripper and servos after only that arm's own short setup.
That arm was then moved to a kitchen counter, where it succeeded in 41 of 50 trials with
the same recordings, demonstrations and code.

The results suggest that for many tabletop tasks a pretrained VLM already has
the planning and perception that is needed, and that what is missing is an
interface that keeps it away from geometry and unsafe motion. The main costs
are speed and blind contact. Faster models, a second view while an object is
held, and combining \crane{}'s planning with learned policies for contact-rich
steps such as folding are natural next steps.

\bibliographystyle{plainnat}
\bibliography{refs}

\end{document}